\documentclass{article}

\usepackage{microtype}
\usepackage{graphicx}
\usepackage{booktabs}
\usepackage[hyperfootnotes=false]{hyperref}

\usepackage[preprint]{icml2027}
\usepackage{amsmath,amssymb}
\usepackage{float,placeins,xurl}

\hypersetup{pdfsubject={Preprint}}
\renewcommand{\today}{December 2026}
\newcommand{\pp}{\,pp}
\graphicspath{{figures/}}

\icmltitlerunning{PRISM: Precision Recovery in Quantized DINOv3 Vision Models}

\begin{document}

\twocolumn[
\icmltitle{PRISM: Precision Recovery through Importance and Sensitivity Mapping in Quantized DINOv3 Vision Models}

\begin{icmlauthorlist}
\icmlauthor{Nathanael Ren}{duke}
\icmlauthor{Mathew Chu}{duke}
\icmlauthor{Darren Li}{duke}
\icmlauthor{Hemasai Suhas Kurapati}{duke}
\end{icmlauthorlist}
\icmlaffiliation{duke}{Duke University, Durham, North Carolina, USA}
\icmlcorrespondingauthor{Nathanael Ren}{nathanael.ren@duke.edu}
\icmlcorrespondingauthor{Mathew Chu}{mathew.chu@duke.edu}
\icmlcorrespondingauthor{Darren Li}{darren.li@duke.edu}
\icmlcorrespondingauthor{Hemasai Suhas Kurapati}{hema.suhask@duke.edu}
\icmlkeywords{Quantization, Mixed Precision, DINOv3, Vision Backbones}

\vskip 0.3in
]

\printAffiliationsAndNotice{}

\begin{abstract}
Symmetric per-channel INT4 quantization of DINOv3 vision backbones reduces ImageNet accuracy in our simulations. In an attempt to restore accuracy, we selectively restore weights to higher precision. We compare selection metrics plus a random baseline across weight, channel, attention-head, block, and layer restoration granularities on ViT-B/16 and ConvNeXt-B. Gradient weighting recovers 88.0--90.6\% of the FP32--INT4 gap at a 5\% per-weight budget on ImageNet-1k. On ImageNet-100, salient-region calibration improved some low-budget ViT channel results over standard activation weighting, with inconsistent gains over random regions. In native NVFP4 benchmarks on an RTX 5080 Laptop GPU, gradient-weighted channel restoration at 5\% on ViT and 2\% on ConvNeXt brought both models within 0.14 percentage points of dense BF16 accuracy. The ViT configuration used 68\% less resident GPU model memory and achieved 32\% higher batch-32 throughput under CUDA graphs, with higher batch-1 latency. On the RTX 3080, full W8A8 achieves higher accuracy and uses less resident storage than the tested W4A8 channel-restoration settings.
\end{abstract}

\section{Introduction}

Computer Vision (CV) models are used in a wide variety of applications, from self-driving cars to medical imaging. While these models have grown increasingly powerful and accurate, they have grown substantially in memory size. For example, the ViT-H version of Meta's Segment Anything Model contains 641 million parameters, requiring approximately 2.6 GB just to store its weights in FP32 \cite{kirillov2023segment,zhang2024efficientvit}. Since many CV applications require models to run locally and are significantly hardware constrained, memory performance is very important. Similarly, CV is often deployed on real-time robotic systems, where fast processing is critical to enable the system to respond to its environment quickly. In these instances, latency is crucially important. These two constraints often coincide. A self-contained device that interacts with its environment (e.g., robotics, autonomous-control systems) is likely to be both hardware-constrained and require low latency. System-level approaches such as Nixie~\cite{xu2026nixie} address GPU memory constraints through efficient temporal multiplexing of applications, complementing model-level approaches that reduce the memory footprint of individual models. Weight quantization addresses memory, but symmetric per-channel INT4 quantization of DINOv3 ViT-B/16 lowers ImageNet-100 top-1 accuracy from 93.50\% to 70.34\% in our simulation.

Mixed precision restores a fraction of weights to high precision to recover accuracy while retaining much of the memory savings. The two questions we study are \textit{which} weights to restore and \textit{at what granularity} restoration maps to real kernels. Per-weight selection is a flexible reference, and grouping weights lets our kernels use dense high-precision branches. Prior work selects precision via Hessian sensitivity (HAWQ, \citealp{dong2019hawq}), hardware-aware reinforcement learning (HAQ, \citealp{wang2019haq}), edge latency optimization (FreeBits, \citealp{rutishauser2023freebits}), or activation-aware scaling (AWQ, \citealp{lin2024awq}). OWQ and SpQR retain selected sensitive weights at higher precision~\cite{lee2023owq,dettmers2023spqr}. Prior work also studies first-order sensitivity, dependence on quantization configurations, and vision-specific quantization~\cite{chauhan2023firstorder,misra2026mixquant,yang2026hadamard,su2026fastround}.

PRISM (Precision Recovery through Importance and Sensitivity Mapping) compares selection metrics while holding the quantizer, probe, dataset, and budget fixed. We sweep restoration units from individual weights to whole layers and export selected points to native INT8 and NVFP4 kernels. Mixed-precision training \cite{micikevicius2018mixed} and efficient-ViT designs \cite{zhang2024efficientvit} motivate the memory problem but study training throughput and architecture design.

This project evaluates mixed-precision selection on DINOv3 ViT-B/16 and ConvNeXt-B backbones~\cite{simeoni2025dinov3,meta2025dinov3modelcard}. We use symmetric per-channel INT4 fake quantization, fixed logistic probes on ImageNet-100 (126\,689 train / 5\,000 val) and ImageNet-1k~\cite{ilsvrcImagenet1kHub} (100\,000 train / 50\,000 val), eight selection methods (seven metrics plus a 5-seed random baseline), and restoration granularities from per-weight down to whole layers. Selected operating points are exported to native INT8 (RTX 3080, Ampere) and NVFP4 (RTX 5080 Laptop, Blackwell) kernels and benchmarked for accuracy, backbone latency and throughput, and GPU memory.

Our central result is that \textbf{restoring 5\% of gradient-selected weights recovers $\sim$90\% of the per-channel fake-INT4 accuracy loss}. In native NVFP4, gradient-weighted channel restoration at 5\% on ViT and 2\% on ConvNeXt brought both models within \textbf{0.14 percentage points of dense BF16 accuracy} while \textbf{reducing resident GPU model storage by roughly two-thirds}. The faster restoration granularity depended on batch size. Across 20 matched ViT comparisons under CUDA graphs, head restoration had lower latency in 15 cases at batch 1, while channel restoration had higher throughput in 19 cases at batch 32.

\section{Method}
\label{sec:protocol}

\subsection{Quantization and evaluation protocol}

We take pretrained DINOv3 ViT-B/16~\cite{dosovitskiy2021vit} (85.52M eligible weights) and ConvNeXt-B~\cite{liu2022convnext} (87.4M eligible weights) timm~\cite{wightman2019timm} checkpoints and remove the classification head. For each backbone and dataset, we freeze the pretrained backbone, extract FP32 features from the training split, and fit a feature standardizer and logistic-regression classifier. We keep both fixed within each evaluation protocol. To simulate INT4, we apply symmetric per-output-channel fake quantization to the backbone's linear and convolutional weights. Each nonzero output row uses a scale of $\max_i|w_{ji}|/7$, with rounded codes clipped to $[-7,7]$. At each restoration budget, we copy the selected weights back to their original FP32 values and evaluate the resulting backbone with the same classifier.

We use the CMC 100-class manifest~\cite{tian2020cmc,cmcImagenet100Manifest} for ImageNet-100~\cite{asafaaImagenet100Cmc}, with 126,689 training images and 5,000 validation images. Within each matched comparison, we use the same subset of training images to estimate activation second moments, per-image gradients, and Hessian diagonals, as required by each method. We use 512 calibration images for the grouped ImageNet-100 sweeps, 500 for the matched saliency experiments, and 2,000 for ImageNet-1k. In the saliency experiments, we use the same 500 images for the standard activation, gradient, and salient-region methods. Saliency changes which spatial positions contribute to the activation statistics. Calibration images come from the same training split used to fit the probe.

For the standard sweeps with five random masks, we report the mean and sample standard deviation across seeds 0--4. In the original sweeps, we evaluate one mask per configuration for the other methods with the probe and calibration setup held fixed. For grouped restoration, we rank groups by their mean weight score and skip any group that would exceed the remaining budget. We report the actual fraction restored because groups can leave part of the budget unused and some archived runs used a rule that allowed overshoot (Appendix~\ref{app:group}).

We use top-1 accuracy as our primary metric and report macro-F1 as a secondary measure. We compare simulated restoration against the FP32 and 0\%-restored fake-INT4 baselines. The ViT coarse sweep uses a separate probe fit (93.68\% FP32 versus 93.50\% in the fine sweep). The NVFP4 benchmarks use paired BF16 references.

\textit{ImageNet-1k.} We use ImageNet-1k~\cite{russakovsky2015imagenet} to test whether the recovery patterns seen on ImageNet-100 hold on a larger classification task. For each backbone, we fit a fixed linear probe on FP32 features from 100\,000 training images (100 per class, seed 0). We then use 2\,000 training images (two per class) to compute the calibration statistics and evaluate every configuration on all 50\,000 validation images. We also use the same fake-INT4 quantizer and seven standard selection methods as on ImageNet-100, sweeping from 0\% to 50\% weight restoration in 5-percentage-point steps. For random restoration, we averaged the classification accuracy results over seeds 0--4.

\subsection{Selection metrics}

Each eligible weight receives a restoration score using $\Delta w_i = w_i - Q(w_i)$. In per-weight simulation, the top-$k$ fraction is restored to FP32 (cumulative fractions).
\begin{enumerate}
    \item \textbf{Squared error} uses $s_i = (\Delta w_i)^2$ as a reference.
    \item \textbf{Normalized error} uses $(\Delta w_i)^2 / \mathrm{Var}(\text{kernel})$ to test whether squared error is a scale artifact.
    \item \textbf{Weight magnitude} uses $|w_i|$ as a control.
    \item \textbf{Activation weighting} uses $(\Delta w_{ji})^2 \cdot \mathbb{E}[x_i^2]$, where $x_i$ is the input activation for weight $w_{ji}$.
    \item \textbf{Gradient weighting} uses $|\Delta w_i| \cdot \mathrm{mean}|\partial L / \partial w_i|$ over per-image cross-entropy gradients.
    \item \textbf{Signed Hessian} estimates $\tfrac{1}{2}\,\mathrm{diag}(H)_i\,(\Delta w_i)^2$ from Rademacher probes~\cite{bekas2007diagonal}. The original ImageNet-100 sweep uses 32 probes and 512 images. We retain the signs, which deprioritizes negative estimates.
    \item \textbf{Salient-region activation weighting} scores spatial regions. For each calibration image, we score each spatial region with embedding $e_p$ by $a_p = |e_p^\top \nabla_{e_p} z_y|$, where $z_y$ is the fixed probe's logit for the true class. This score estimates how much the logit would change if we zeroed the region's embedding. We retain the top 25\% of regions per image and use their corresponding spatial positions to estimate the input activation second moments. We then score each weight as $s_{ji} = (\Delta w_{ji})^2 \mathbb{E}_{\mathrm{salient}}[x_i^2]$. This uses the same weight-scoring rule as standard activation weighting, with the average restricted to the selected regions. The resulting restoration mask is fixed during inference.
    \item \textbf{Random} serves as a control. We restore weights at random in simulation, testing across $5$ different seeds.
\end{enumerate}

\subsection{Restoration granularity and deployment}
\label{sec:granularity}

We compare five restoration granularities.

\begin{enumerate}
    \item \textbf{Weight} restoration selects individual weights based on score.
    \item \textbf{Channel} restoration selects weights per channel (e.g., per output row in linear projections).
    \item \textbf{Head} restoration selects weights per head. Each group of restored weights contains the corresponding rows of the Q, K, and V projections along with the matching input columns of the output projection for ViT. For MLPs, head grouping groups an expansion row with its matching contraction column.
    \item \textbf{Block} restoration uses Block32 or Block128. Block32 groups contiguous weights in the flattened tensor, while Block128 groups contiguous weights within an output row.
    \item \textbf{Layer} restoration selects an entire weight tensor.
\end{enumerate}

Groups are ranked by their mean per-weight score. We report the actual restored fraction for runs that allowed budget overshoot.

In the first stage of the project, fake-INT4 quantization used FP32 operations to measure accuracy. To measure inference cost, deployment onto hardware is required. We opted to deploy selected channel masks for both backbones, and head masks for ViT onto an RTX 5080 Laptop GPU (Blackwell \texttt{scaled\_mm}). The low-precision weights and activations are packed into NVFP4, while restored rows use BF16 weights and activations. Channel restoration computes the two sets of output channels (quantized \& FP) separately and puts them back in order. For attention output projection, head restoration splits the input columns and sums the two partial outputs. ConvNeXt grouped and depthwise convolutions remain in BF16 in both native paths. We then evaluate accuracy with the same fixed probe and compare backbone latency, throughput, and GPU memory against dense BF16. The timed forward inference time includes activation packing and recombination. In addition to 5080 deployment, we also implemented kernels for deployment via INT8 split-GEMM + Triton~\cite{tillet2019triton} merge on RTX 3080 (Ampere \texttt{int\_mm} + BF16 restored branch). This path stores W4-valued codes in INT8 tensors. 

The full-model harness includes NVTX markers and Nsight Systems capture hooks for validation. In a separate ViT attention microbenchmark, PyTorch Profiler confirmed that the mixed path dispatched NVFP4 matrix multiplications.

\section{Simulation Results}

\subsection{ViT-B/16 Simulated Recovery on ImageNet-100}

\begin{table}[t]
    \centering
    \caption{ViT-B/16 ImageNet-100 top-1 (\%), per-weight restoration; FP32 93.50, INT4 70.34. Random: mean $\pm$ std, 5 masks.}
    \label{tab:in100-vit-recovery}
    \footnotesize
    \begin{tabular}{@{}lcccc@{}}
    \toprule
    & \multicolumn{4}{c}{Eligible weights restored} \\
    \cmidrule(l){2-5}
    Selection metric & 1\% & 2\% & 5\% & 10\% \\
    \midrule
    Activation-weighted & \textbf{89.60} & \textbf{90.22} & 91.16 & \textbf{92.12} \\
    Gradient-weighted   & 87.54 & 89.84 & \textbf{91.38} & 91.70 \\
    Squared error       & 83.32 & 85.60 & 86.44 & 87.16 \\
    Normalized error    & 83.74 & 86.22 & 86.92 & 87.30 \\
    Signed Hessian      & 84.94 & 85.66 & 86.42 & 86.78 \\
    Weight magnitude    & 68.52 & 68.38 & 70.08 & 73.66 \\
    Random              & \shortstack{71.69\\$\pm 0.66$}
                        & \shortstack{72.45\\$\pm 1.16$}
                        & \shortstack{73.25\\$\pm 1.40$}
                        & \shortstack{76.89\\$\pm 1.64$} \\
    \bottomrule
    \end{tabular}
\end{table}

There are two main observations that we take away from the results in Table~\ref{tab:in100-vit-recovery}. First, accuracy recovers quickly under this quantizer. At 1\% per-weight restoration, activation weighting reached 89.60\% top-1 from a 70.34\% fake-INT4 baseline. At 5\%, gradient weighting reached 91.38\%, recovering 90\% of the gap to the 93.50\% FP32 reference.

Second, we can see that activation and gradient weighting are the best recovery mechanisms on ViT-B/16, with hessian, squared, and normalized clumped together in a second tier, and magnitude often worse (frequently losing to our 0\%-restored baseline). However, one is not always better than the other, with 5\% showing a preference towards gradient weighting, while 1\%, 2\%, and 10\% show a preference for activation weighting.

Full results on quantization simulation on ViT-B/16 can be found in Table~\ref{tab:vit-weight} in the appendix.

\subsection{ConvNeXt-B Simulated Recovery on ImageNet-100}

\begin{table}[t]
    \centering
    \caption{ConvNeXt-B ImageNet-100 top-1 (\%), per-weight restoration; FP32 94.24, INT4 85.26. Random: mean $\pm$ std, 5 masks.}
    \label{tab:in100-convnext-recovery}
    \footnotesize
    \begin{tabular}{@{}lcccc@{}}
    \toprule & \multicolumn{4}{c}{Eligible weights restored} \\
    \cmidrule(l){2-5} Selection metric & 1\% & 2\% & 5\% & 10\% \\
    \midrule Activation-weighted & 85.96 & 86.42 & 87.30 & 87.14 \\
    Gradient-weighted & \textbf{93.02} & \textbf{93.48} & \textbf{93.46} & \textbf{93.46} \\
    Squared error & 88.48 & 89.26 & 90.28 & 90.96 \\
    Normalized error & 88.56 & 88.76 & 89.84 & 91.00 \\
    Signed Hessian & 90.30 & 90.76 & 91.66 & 92.00 \\
    Weight magnitude & 85.56 & 85.94 & 86.42 & 85.92 \\
    Random & \shortstack{85.80\\$\pm 0.17$} & \shortstack{86.00\\$\pm 0.20$} & \shortstack{86.78\\$\pm 0.23$} & \shortstack{87.86\\$\pm 0.35$} \\
    \bottomrule
    \end{tabular}
\end{table}

\begin{figure}[t]
\centering
\includegraphics[width=\columnwidth]{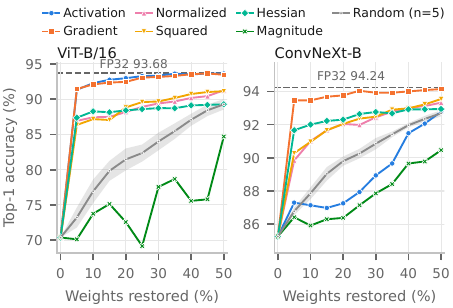}
\caption{Top-1 accuracy under per-weight restoration on ImageNet-100 (simulated fake INT4), 0--50\% in 5-point steps; 0\% is full INT4 (ViT 70.38, ConvNeXt 85.26). Random: mean $\pm$1 std over 5 masks; other metrics use one mask. The ViT panel uses a separate probe fit (FP32 93.68) from Table~\ref{tab:in100-vit-recovery}.}
\label{fig:recovery}
% \Description{Two line charts of top-1 accuracy against weights restored for seven selection metrics. On ViT, gradient and activation weighting jump from 70\% to about 91\% at 5\% restored. On ConvNeXt, gradient weighting leads, while activation weighting stays below random from 10\% to 45\%. Magnitude stays below random on ViT.}
\end{figure}

From Table~\ref{tab:in100-convnext-recovery}, we see that ConvNeXt-B lost less accuracy to full INT4 quantization than ViT did (8.98pp against 23.16pp), and gradient-weighted restoration recovered most of that loss on a small budget. One noticeable difference with ConvNeXt-B and ViT is that gradient-weighting outperformed all other metrics for these budgets. However, other selection metrics varied: activation and gradient weighting were similar in performance on ViT, while on ConvNeXt, gradient beat activation weighting by 6.16 percentage points. With this, signed hessian was able to take 2nd place at all four selected budgets. This shows that model selection impacts selection metric performance. However, both models were able to recover around 90-91\% of the accuracy gap at 5\% of gradient scored weights restored, under the per-channel quantizer (Figure~\ref{fig:recovery}).

Full results on quantization simulation on ConvNeXt can be found in Table~\ref{tab:convnext} in the appendix.

\subsection{Salient-region Activation on ImageNet-100}

The salient-region activation metric was also run on ImageNet-100, using the same checkpoint, probe, quantizer, 500 training calibration images, and validation split. 

\begin{table}[t]
\centering
\caption{ImageNet-100 top-1 accuracy (\%).
Sal., Act., and Grad.\ denote salient-region activation, standard
activation, and gradient weighting. Bold marks the highest observed score for each comparison.}
\footnotesize
\label{tab:saliency-matched}
\setlength{\tabcolsep}{3pt}
\begin{tabular*}{\columnwidth}{@{\extracolsep{\fill}}l*{6}{r}@{}}
\toprule
& \multicolumn{3}{c}{Per-weight}
& \multicolumn{3}{c}{Channel} \\
\cmidrule(lr){2-4}\cmidrule(l){5-7}
Restored & Sal. & Act. & Grad. & Sal. & Act. & Grad. \\
\midrule
\multicolumn{7}{@{}l}{\textit{ViT-B/16}} \\
1\% & 89.26 & \textbf{89.56} & 87.54 & \textbf{87.00} & 75.20 & 56.56 \\
2\% & 89.68 & \textbf{90.28} & 89.96 & \textbf{87.46} & 67.32 & 82.30 \\
5\% & 91.00 & 91.32 & \textbf{91.44} & \textbf{88.04} & 88.02 & 86.40 \\
10\% & 91.88 & \textbf{92.26} & 92.08 & 89.00 & 89.06 & \textbf{89.50} \\
\midrule
\multicolumn{7}{@{}l}{\textit{ConvNeXt-B}} \\
1\% & 86.16 & 86.08 & \textbf{93.24} & 84.98 & 85.06 & \textbf{92.36} \\
2\% & 86.70 & 86.52 & \textbf{93.44} & 85.44 & 85.38 & \textbf{92.44} \\
5\% & 87.20 & 87.46 & \textbf{93.38} & 85.72 & 85.86 & \textbf{92.92} \\
10\% & 87.36 & 87.24 & \textbf{93.62} & 86.34 & 86.20 & \textbf{93.08} \\
\bottomrule
\end{tabular*}
\end{table}

From Table~\ref{tab:saliency-matched}, we can see the highest gains in the ViT-B/16 channel granularity restoration, where saliency led both activation and gradient weighting at 1\%, 2\%, and 5\%. The gain over standard activation weighting was 11.80, 20.14, and 0.02\pp{}, respectively. For per-weight restoration, activation or gradient weighting led at the displayed budgets on both models.

As a baseline, we also selected a random quarter of regions. True salient regions beat it in only 3 of 8 comparisons (Table~\ref{tab:saliency-controls}), so the benefit of saliency itself is inconclusive and needs further testing.

\subsection{ImageNet-1k}
\label{sec:in1k}

We repeated the per-weight sweep on ImageNet-1k for both backbones and scored all 50\,000 validation images. INT4 cost more on the harder task. ViT fell from 74.89\% to 48.01\%, a 26.9pp loss against 23.3pp on ImageNet-100. ConvNeXt fell from 79.58\% to 63.45\%, and its 16.1pp loss was 1.8 times the 9.0pp it lost on ImageNet-100.

\begin{table}[t]
\centering
\caption{Per-weight top-1 accuracy at a 5\% FP32 budget, with the percent of the FP32-INT4 gap recovered in parentheses. Random is the 5-seed mean. ImageNet-100 columns come from the 0-50\% sweeps; the ViT one uses a different probe fit (FP32 93.68\%) from the fine grid of Table \ref{tab:vit-weight} (93.50\%).}
\label{tab:in1k-main}
\footnotesize
\setlength{\tabcolsep}{1.1pt}
\begin{tabular}{@{}lcccc@{}}
\toprule
 & \multicolumn{2}{c}{ViT-B/16} & \multicolumn{2}{c}{ConvNeXt-B} \\
\cmidrule(lr){2-3}\cmidrule(l){4-5}
Method & IN-100 & IN-1k & IN-100 & IN-1k \\
\midrule
FP32 & 93.68 & 74.89 & 94.24 & 79.58 \\
INT4 & 70.38 & 48.01 & 85.26 & 63.45 \\
\midrule
Gradient & 91.44 (90.4) & 71.65 (88.0) & 93.46 (91.3) & 78.07 (90.6) \\
Activation & 91.32 (89.9) & 71.32 (86.7) & 87.30 (22.7) & 67.17 (23.1) \\
Normalized & 86.92 (71.0) & 65.14 (63.7) & 89.84 (51.0) & 70.78 (45.4) \\
Squared & 86.34 (68.5) & 64.48 (61.3) & 90.28 (55.9) & 71.73 (51.3) \\
Hessian & 87.36 (72.9) & 62.67 (54.5) & 91.66 (71.3) & 74.70 (69.8) \\
Random & 73.22 (12.2) & 50.23 (8.3) & 86.78 (16.9) & 65.71 (14.0) \\
Magnitude & 70.14 ($-$1.0) & 47.96 ($-$0.2) & 86.42 (12.9) & 65.09 (10.1) \\
\bottomrule
\end{tabular}
\end{table}

\begin{figure}[!htb]
\centering
\includegraphics[width=\columnwidth]{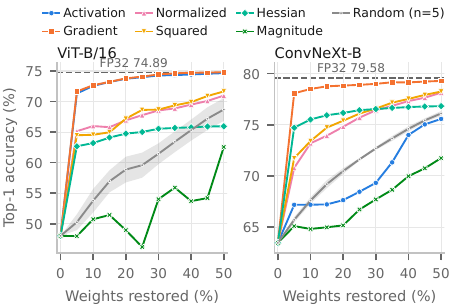}
\caption{ImageNet-1k per-weight accuracy recovery, 0--50\% in 5-point steps, for ViT-B/16 (left; FP32 74.89\%, INT4 48.01\%) and ConvNeXt-B (right; FP32 79.58\%, INT4 63.45\%). Random shows the mean $\pm$1 sample std over five masks; other metrics are single deterministic masks. Simulated fake INT4.}
\label{fig:in1k-metrics}
\end{figure}

From Table~\ref{tab:in1k-main}, we see that fake INT4 caused a larger accuracy drop for ImageNet-1k than on ImageNet-100 for both backbones. Even with that larger gap, restoring 5\% of weights using gradient weighting recovered 88.0\% of the lost accuracy on ViT and 90.6\% on ConvNeXt. Activation weighting stayed close to gradient weighting on ViT, while gradient weighting led by a wider margin on ConvNeXt. In the 5-percentage-point sweep, gradient weighting first came within one percentage point of FP32 at 25\% restoration on ViT and 15\% on ConvNeXt (see Figure~\ref{fig:in1k-metrics}). Small budgets therefore recovered most of the lost accuracy, while getting close to FP32 required substantially more weights. This recovery pattern holds on both datasets under the same per-channel fake-INT4 quantizer.

\section{Deployment Results}

\subsection{Selecting configurations for deployment}
We selected two restoration budgets from the ImageNet-100 simulation sweeps.
We first select 2\% since per-weight restoration already reached 90.22\% top-1 on ViT-B/16
with activation weighting and 93.48\% on ConvNeXt-B with gradient weighting.
We then select 5\% since per-weight gradient selection recovered about 90\% of the accuracy lost to
fake INT4 on both backbones. We used these budgets to test whether a small
set of high-precision weights can increase accuracy while maintaining memory and/or latency advantages of quantization.

For native NVFP4, we restored whole output channels on both backbones and 
tested attention heads and their corresponding MLP grouping on ViT.
These groups let us run the selected weights as dense BF16 operations
alongside the packed low-precision operations. We compared activation,
gradient, and salient-region weighting on both models. On ViT we also
tested the remaining standard metrics and spatial calibration controls.
For each backbone we kept two references, dense BF16 and NVFP4 with
0\% restored. The first measures the total effect of deployment. The
second isolates the gain from restoring weights within the native format.

\subsection{Comparing simulation and deployment}
Table~\ref{tab:deployment-transfer} compares the simulated and native
channel results using the same 5,000 ImageNet-100 validation images.
On ConvNeXt, gradient weighting led at both budgets in both settings.
The budget ordering changed. Simulation favored 5\% over 2\%
(92.92\% versus 92.44\%), while NVFP4 favored 2\% (94.24\% versus
93.96\%). On ViT, the metric ordering also changed. At 5\%, salient-region
and standard activation weighting were nearly tied in simulation
(88.04\% and 88.02\%), ahead of gradient weighting (86.40\%). On NVFP4,
gradient weighting led at 93.52\%. The best measured native points were
therefore gradient-selected channels at 5\% on ViT and 2\% on ConvNeXt.
They gained 1.80 and 0.84 percentage points over their respective
0\% controls. ViT finished 0.06 points below dense BF16. ConvNeXt
finished 0.14 points above it, a difference of seven validation images.

\begin{table}[htbp]
\caption{ImageNet-100 channel restoration, top-1 accuracy (\%).
Sim.\ uses fake INT4. Native uses NVFP4 on the RTX 5080 Laptop GPU.
The dense row uses FP32 in simulation and BF16 on the GPU.}
\footnotesize
\label{tab:deployment-transfer}
\centering
\setlength{\tabcolsep}{3pt}
\begin{tabular*}{\columnwidth}{@{\extracolsep{\fill}}lrrrr@{}}
\toprule
& \multicolumn{2}{c}{ViT-B/16} & \multicolumn{2}{c}{ConvNeXt-B}\\
\cmidrule(lr){2-3}\cmidrule(l){4-5}
Configuration & Sim. & Native & Sim. & Native\\
\midrule
Dense & 93.68 & 93.58 & 94.08 & 94.10\\
0\% restored & 70.38 & 91.72 & 85.42 & 93.40\\
\midrule
2\% activation & 67.32 & 91.92 & 85.38 & 93.36\\
2\% gradient & 82.30 & 92.86 & 92.44 & \textbf{94.24}\\
2\% salient-region & 87.46 & 91.98 & 85.44 & 93.30\\
\addlinespace[2pt]
5\% activation & 88.02 & 92.08 & 85.86 & 93.28\\
5\% gradient & 86.40 & \textbf{93.52} & 92.92 & 93.96\\
5\% salient-region & 88.04 & 92.18 & 85.72 & 93.40\\
\bottomrule
\end{tabular*}
\end{table}

The largest difference between simulation and deployment was already
present at 0\%. Relative to each implementation's dense reference,
ViT lost 23.30 percentage points in fake INT4 and 1.86 in NVFP4.
The corresponding losses on ConvNeXt were 8.66 and 0.70 points.
The simulator rounded weights to a uniform signed
integer grid with one scale per output channel, then evaluated the
dequantized weights with FP32 activations. The native path packed the
original weights into the nonuniform E2M1 floating-point format, with
a scale for every 16 values and an additional tensor scale~\cite{alvarez2025nvfp4}. It also
packed activations for the low-precision matrix multiplies. ConvNeXt
kept its grouped and depthwise convolutions in BF16 even at 0\% restoration.
The finer scales can represent local variation within a channel, but
these runs changed several factors together. They establish the accuracy
of the two implementations.

To isolate the effect of scale granularity, we retain INT4 and FP32 execution and use one scale per 16 values. Unrestored accuracy rises from 70.34\% to 91.32\% on ViT and from 85.26\% to 93.56\% on ConvNeXt. The FP32 block scales give a nominal payload of 6 bits per weight. With FP8 block scales at NVFP4's nominal 4.5-bit payload, INT4 reaches 91.02\% and 93.38\%, respectively. Appendix~\ref{app:controls} also separates the contributions of restoring weights and restoring activation precision.

\subsection{Latency (batch-1) and throughput (batch-32)}
Table~\ref{tab:deployment-speed} follows the two highest-accuracy
configurations through the timing benchmark. We timed warmed backbone
forward passes under CUDA graphs~\cite{nvidiaCudaGraphs}, including activation packing and
output recombination. Batch-1 latency measures the delay for one image.
Batch-32 throughput is 32 divided by the median batch time in seconds.
The timings exclude data loading and the linear probe.

\begin{table}[htbp]
\caption{RTX 5080 Laptop GPU performance under CUDA graphs. Dense timings
are from the benchmark paired with each restored model. The 0\% runs were
timed separately. F1 is validation macro-F1 (\%).}
\footnotesize
\label{tab:deployment-speed}
\centering
\setlength{\tabcolsep}{3pt}
\begin{tabular*}{\columnwidth}{@{\extracolsep{\fill}}lrrr@{}}
\toprule
Configuration & F1 & Batch 1 (ms) & Batch 32 (img/s)\\
\midrule
\multicolumn{4}{@{}l}{\textit{ViT-B/16}}\\
Dense BF16 & 93.52 & 2.03 & 887\\
NVFP4, 0\% & 91.64 & 1.55 & 1,395\\
5\% gradient channels & 93.48 & 2.25 & 1,174\\
\midrule
\multicolumn{4}{@{}l}{\textit{ConvNeXt-B}}\\
Dense BF16 & 94.08 & 2.20 & 1,245\\
NVFP4, 0\% & 93.38 & 2.01 & 1,620\\
2\% gradient channels & 94.20 & 2.60 & 1,377\\
\bottomrule
\end{tabular*}
\end{table}

\begin{figure}[htbp]
\centering
\includegraphics[width=.62\columnwidth]{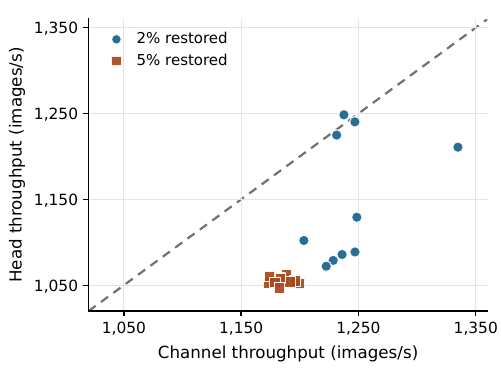}
\caption{ViT NVFP4 batch-32 throughput at 2\% and 5\% restoration.
Each point compares heads and channels for the same selection metric
and budget. Points below the diagonal favor channels.}
\label{fig:deployment-throughput}
% \Description{Scatterplot of head versus channel throughput. Nineteen
% of twenty paired points fall below the equal-throughput line.}
\end{figure}

For ViT, batch-32 throughput was 1,395 images/s in the unrestored run
and 1,174 images/s with restored channels, still 32\% above paired
dense BF16. ConvNeXt followed the same pattern at 1,620 and 1,377
images/s, with the restored model 11\% above paired dense BF16. The
restored and unrestored runs were timed separately. At batch 1, both
restored models took longer than their paired dense controls. Granularity also mattered within ViT. Across 20 comparisons
at the same metric and requested budget, heads had lower batch-1 latency in 15,
while channels had higher batch-32 throughput in 19
(Figure~\ref{fig:deployment-throughput} and Table~\ref{tab:deploy-pairs}).

In the earlier RTX 3080 runs, ViT reached 86.98\% top-1 at 2.38\,ms with
2\% activation-selected heads and 88.04\% at 2.42\,ms with 5\%
activation-selected channels. Their paired dense batch-1 times were
2.61 and 2.58\,ms, respectively. The full comparison below uses the
additional RTX 3080 measurements.

\subsection{Memory savings (at selected budgets)}
On ViT, NVFP4 reduced resident model storage from 163.4 to 46.2\,MiB
before restoration. Restoring channels containing 5\% of eligible weights brought
storage to 52.7\,MiB, an additional 6.5\,MiB for the 1.80-point
accuracy gain. ConvNeXt went from 167.0\,MiB dense to 48.4\,MiB at
0\% and 50.9\,MiB at 2\%, an additional 2.43\,MiB for 0.84 points
of accuracy.
The restored models therefore used 68\% and 70\% less resident model
storage than dense BF16, respectively.

\begin{figure}[htbp]
\centering
\includegraphics[width=.78\columnwidth]{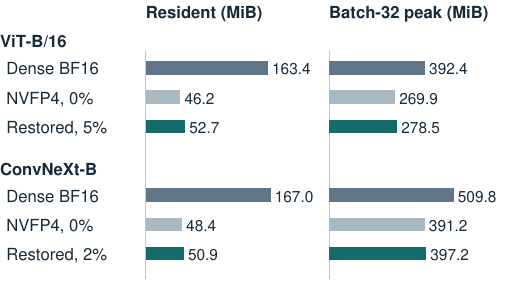}
\caption{Resident model tensors and peak allocated GPU memory during
batch-32 CUDA-graph inference. Restored configurations use
gradient-selected channels at 5\% on ViT and 2\% on ConvNeXt.}
\label{fig:deployment-memory}
% \Description{For both backbones, the zero-restoration model uses the
% least memory, followed by the restored model and then dense BF16.
% Batch-32 peak allocation is higher than resident storage in every case.}
\end{figure}

Peak allocation also includes activations and temporary tensors
(Figure~\ref{fig:deployment-memory} and Table~\ref{tab:deploy-memory}). At batch 32, ViT used
278.5\,MiB at 5\% restoration versus 392.4\,MiB dense. ConvNeXt
used 397.2\,MiB at 2\% versus 509.8\,MiB dense. The corresponding
savings during inference were 29\% and 22\%.

\FloatBarrier
\subsection{INT8 deployment on the RTX 3080}

We compare with full W8A8 because the RTX 3080 stores W4 codes in INT8 tensors (Table~\ref{tab:3080}). At 82.76\,MiB of resident storage, W8A8 reaches 93.52\% on ViT versus 74.12\% for unrestored W4A8. At 85.39\,MiB on ConvNeXt, the two paths reach 94.10\% and 89.76\%, respectively. W8A8 also achieves higher accuracy and uses less resident storage than the tested 2\% and 5\% deployment-shaped restoration points. ConvNeXt's W8A8 peak allocation at batch 32 exceeds that of dense BF16, illustrating the distinction between resident storage and peak memory.

At 2\% channel restoration, evaluating gradients at fake-INT4 weights raises mean native ViT accuracy from 76.06\% to 89.16\% across three matched calibration subsets. The same change gives little benefit on ConvNeXt. Appendix~\ref{app:controls} details the calibration and paired uncertainty.

\section{Limitations and Conclusion}

\textit{Limitations.} In the original sweeps, we evaluated every metric except random with one mask and one fixed probe per protocol, and a probe refit alone moved ViT FP32 accuracy on ImageNet-100 by 0.18\pp{}. Activation and gradient weighting stayed within 0.56\pp{} of each other on ViT from 2\% to 10\% per-weight restoration in the fine sweep, leaving their ordering uncertain. In the ImageNet-1k sweeps, the two halves of the Hessian probe set agreed on the sign of a weight's estimate about 50\% of the time on both backbones. For saliency, a random quarter of regions scored higher than the salient quarter in 5 of 8 comparisons, so we cannot credit the ViT channel gains to saliency. Our NVFP4 deployment numbers come from one RTX 5080 Laptop GPU on ImageNet-100. Across the 21 runs of the ViT channel and head comparison, dense BF16 batch-1 latency ranged from 2.00 to 2.47\,ms, with paired controls for each configuration. On ImageNet-1k, we ran only the per-weight simulation. Calibration subsets come from the probe-fitting training split, and repeated use of the ImageNet-100 validation split makes the comparisons exploratory.

\textit{Conclusion.} In simulation, gradient weighting at a 5\% budget recovered 88.0--91.3\% of the per-channel fake-INT4 accuracy loss on both backbones and both datasets. Activation weighting did about as well on ViT. On ConvNeXt, however, it recovered only 23\% of the loss at the same budget and fell below random restoration from 10\% to 45\%. Restoring in groups also cost accuracy. The best 5\% channel result on ViT was 87.96\%, against 91.38\% per-weight.

Native NVFP4 left much less accuracy to recover. With no weights restored, it was within 1.86pp (ViT) and 0.70pp (ConvNeXt) of dense BF16 while using 71--72\% less resident GPU memory. Gradient-weighted channels at 5\% on ViT and 2\% on ConvNeXt brought both models within 0.14pp of dense BF16, with 68--70\% less memory and 32\% (ViT) and 11\% (ConvNeXt) higher batch-32 throughput. Batch-1 latency was higher in both cases. The selection metrics ranked differently in simulation and on NVFP4. In fake INT4, activation-weighted channels beat gradient-weighted channels at 5\% on ViT (87.96\% against 86.38\%), while on NVFP4 gradient weighting led activation weighting by 1.44\pp{}. At that budget, every other channel selection we deployed, including random, stayed within 0.66\pp{} of the unrestored model. This shows that a selection metric should be checked on the deployed number representation standard. Future work should repeat the grouped and native experiments on ImageNet-1k and test selection metrics calibrated directly for the NVFP4 path.

\bibliographystyle{icml2027}
\bibliography{references}

\newpage
\appendix
% Appendix only: stack tables with even spacing; leftover space goes to the column bottom.
\raggedbottom
\renewcommand{\arraystretch}{0.85}
\section*{Appendix}

Unless stated, entries are top-1 accuracy (\%) on the full validation split. Random reports the mean of five masks, with sample standard deviations in parentheses. Other sweep entries report one mask. Bold identifies the highest displayed deterministic result.

\section{ImageNet-100 Per-weight Recovery}

Table~\ref{tab:vit-weight} uses the fixed probe and 512-image calibration set of Table~\ref{tab:in100-vit-recovery} and the group sweeps (FP32 93.50\%). The ViT sweep in Figure~\ref{fig:recovery} uses a separate probe fit and 500-image calibration set (FP32 93.68\%).

\begin{table}[H]
\centering
\caption{ViT-B/16 per-weight recovery, 0--10\% restored (FP32 93.50, INT4 70.34).}
\label{tab:vit-weight}
\scriptsize
\setlength{\tabcolsep}{2.5pt}
\begin{tabular}{@{}rccccccc@{}}
\toprule
\% & Grad & Act & SqErr & Norm & Hess & Mag & Rand \\
\midrule
0 & 70.34 & 70.34 & 70.34 & 70.34 & 70.34 & 70.34 & 70.34 (.00) \\
1 & 87.54 & \textbf{89.60} & 83.32 & 83.74 & 84.94 & 68.52 & 71.69 (.66) \\
2 & 89.84 & \textbf{90.22} & 85.60 & 86.22 & 85.66 & 68.38 & 72.45 (1.16) \\
3 & \textbf{90.98} & 90.64 & 86.10 & 86.50 & 85.86 & 69.40 & 72.64 (1.08) \\
4 & \textbf{90.98} & 90.72 & 86.08 & 86.52 & 86.24 & 69.46 & 72.20 (1.83) \\
5 & \textbf{91.38} & 91.16 & 86.44 & 86.92 & 86.42 & 70.08 & 73.25 (1.40) \\
6 & \textbf{91.54} & 91.40 & 86.18 & 86.72 & 86.40 & 71.20 & 73.52 (1.54) \\
7 & \textbf{91.78} & 91.74 & 86.54 & 87.10 & 86.62 & 71.88 & 74.77 (1.88) \\
8 & 91.64 & \textbf{92.02} & 86.64 & 87.24 & 86.58 & 73.42 & 74.84 (2.24) \\
9 & 91.62 & \textbf{92.18} & 86.96 & 87.10 & 86.78 & 73.36 & 75.57 (2.20) \\
10 & 91.70 & \textbf{92.12} & 87.16 & 87.30 & 86.78 & 73.66 & 76.89 (1.64) \\
\bottomrule
\end{tabular}
\end{table}

\begin{table}[H]
\centering
\caption{ConvNeXt-B per-weight recovery, 0--50\% restored (FP32 94.24, INT4 85.26).}
\label{tab:convnext}
\scriptsize
\setlength{\tabcolsep}{2.5pt}
\begin{tabular}{@{}rccccccc@{}}
\toprule
\% & Grad & Act & SqErr & Norm & Hess & Mag & Rand \\
\midrule
0 & 85.26 & 85.26 & 85.26 & 85.26 & 85.26 & 85.26 & 85.26 (.00) \\
1 & \textbf{93.02} & 85.96 & 88.48 & 88.56 & 90.30 & 85.56 & 85.80 (.17) \\
2 & \textbf{93.48} & 86.42 & 89.26 & 88.76 & 90.76 & 85.94 & 86.00 (.20) \\
3 & \textbf{93.50} & 87.04 & 89.68 & 89.40 & 91.46 & 86.04 & 86.22 (.11) \\
4 & \textbf{93.34} & 87.06 & 89.84 & 89.68 & 91.46 & 86.10 & 86.53 (.16) \\
5 & \textbf{93.46} & 87.30 & 90.28 & 89.84 & 91.66 & 86.42 & 86.78 (.23) \\
6 & \textbf{93.56} & 87.32 & 90.66 & 90.12 & 91.68 & 86.08 & 86.96 (.07) \\
7 & \textbf{93.32} & 87.18 & 90.64 & 90.26 & 91.86 & 86.12 & 87.20 (.44) \\
8 & \textbf{93.36} & 87.06 & 90.58 & 90.52 & 91.84 & 85.92 & 87.55 (.24) \\
9 & \textbf{93.50} & 87.04 & 90.96 & 90.62 & 91.96 & 86.16 & 87.74 (.25) \\
10 & \textbf{93.46} & 87.14 & 90.96 & 91.00 & 92.00 & 85.92 & 87.86 (.35) \\
15 & \textbf{93.68} & 86.98 & 91.66 & 91.66 & 92.22 & 86.30 & 89.04 (.41) \\
20 & \textbf{93.76} & 87.26 & 92.04 & 92.04 & 92.30 & 86.38 & 89.80 (.28) \\
25 & \textbf{94.04} & 87.94 & 92.36 & 91.98 & 92.64 & 87.14 & 90.26 (.28) \\
30 & \textbf{93.92} & 88.94 & 92.48 & 92.44 & 92.76 & 87.86 & 90.85 (.34) \\
35 & \textbf{93.92} & 89.66 & 92.90 & 92.78 & 92.68 & 88.42 & 91.41 (.17) \\
40 & \textbf{94.00} & 91.48 & 92.98 & 93.00 & 92.92 & 89.66 & 91.96 (.13) \\
45 & \textbf{94.08} & 92.06 & 93.22 & 93.12 & 92.92 & 89.78 & 92.34 (.18) \\
50 & \textbf{94.14} & 92.78 & 93.54 & 93.32 & 92.94 & 90.46 & 92.68 (.19) \\
\bottomrule
\end{tabular}
\end{table}

\section{Group Restoration on ImageNet-100}
\label{app:group}

Channel, head, block, and layer groups are ranked by their mean per-weight score (Section~\ref{sec:granularity}). Both backbones use the 512-image calibration protocol of Table~\ref{tab:vit-weight}. A whole layer often exceeds the budget, so layer rows restore more than the stated fraction.

\begin{table}[H]
\centering
\caption{ViT-B/16 group restoration by budget (\%). Uncapped layer groups overshoot the budget by up to 2.6 points. $^\dagger$Capped layer run that stays within the budget (4.83\% restored; gradient and activation only).}
\label{tab:vit-groups}
\scriptsize
\setlength{\tabcolsep}{2.5pt}
\begin{tabular}{@{}rccccccc@{}}
\toprule
\% & Grad & Act & SqErr & Norm & Hess & Mag & Rand \\
\midrule
\multicolumn{8}{@{}l}{\textit{channel}} \\
1 & 55.74 & 75.12 & 78.42 & 79.50 & \textbf{80.62} & 73.72 & 70.38 (.38) \\
2 & 81.68 & 67.38 & 84.52 & 84.88 & \textbf{85.84} & 73.42 & 72.35 (3.07) \\
5 & 86.38 & \textbf{87.96} & 84.56 & 84.58 & 86.98 & 74.54 & 73.02 (3.42) \\
10 & 88.18 & \textbf{89.02} & 87.12 & 84.60 & 87.24 & 76.94 & 71.30 (5.33) \\
20 & 89.14 & \textbf{90.42} & 87.26 & 87.40 & 87.96 & 80.12 & 76.27 (7.36) \\
50 & \textbf{92.48} & 92.38 & 90.98 & 88.62 & 89.48 & 86.28 & 86.55 (3.59) \\
\multicolumn{8}{@{}l}{\textit{head}} \\
1 & 64.32 & 80.00 & 79.50 & \textbf{81.32} & 75.50 & 69.62 & 71.41 (1.37) \\
2 & 66.50 & \textbf{87.50} & 82.42 & 83.00 & 78.34 & 69.12 & 72.36 (1.05) \\
5 & 68.70 & \textbf{88.32} & 83.08 & 83.42 & 80.40 & 77.96 & 74.97 (1.18) \\
10 & 76.58 & \textbf{89.08} & 84.32 & 84.38 & 81.78 & 79.62 & 78.14 (.76) \\
20 & 84.38 & \textbf{90.18} & 88.72 & 85.68 & 84.28 & 80.32 & 82.10 (1.69) \\
50 & 88.78 & \textbf{92.32} & 90.58 & 90.66 & \textbf{92.32} & 86.56 & 88.50 (2.48) \\
\multicolumn{8}{@{}l}{\textit{block32}} \\
1 & 79.04 & 83.98 & 80.86 & 81.96 & \textbf{84.84} & 73.64 & 71.01 (2.30) \\
2 & 83.50 & \textbf{87.44} & 82.02 & 83.58 & 85.28 & 76.22 & 71.75 (2.31) \\
5 & 89.32 & \textbf{89.46} & 83.60 & 84.10 & 86.14 & 76.36 & 73.19 (2.14) \\
10 & \textbf{90.54} & 90.44 & 85.06 & 85.62 & 86.60 & 77.74 & 75.53 (2.75) \\
20 & 90.92 & \textbf{91.82} & 87.94 & 87.74 & 87.14 & 80.56 & 80.14 (1.55) \\
50 & 92.16 & \textbf{93.28} & 90.88 & 89.34 & 88.92 & 85.36 & 89.26 (.70) \\
\multicolumn{8}{@{}l}{\textit{block128}} \\
1 & 59.54 & 79.08 & 80.44 & 81.26 & \textbf{83.58} & 74.00 & 71.42 (1.18) \\
2 & 82.96 & \textbf{86.52} & 83.98 & 85.20 & 85.22 & 74.72 & 71.03 (.79) \\
5 & \textbf{88.44} & 88.24 & 83.48 & 84.48 & 87.06 & 75.10 & 71.06 (2.58) \\
10 & 87.94 & \textbf{89.96} & 85.20 & 85.24 & 87.10 & 74.72 & 72.47 (.93) \\
20 & 89.90 & \textbf{91.30} & 87.42 & 87.06 & 88.26 & 80.32 & 78.87 (3.39) \\
50 & 92.30 & \textbf{93.06} & 90.86 & 88.70 & 89.06 & 83.60 & 88.37 (.99) \\
\multicolumn{8}{@{}l}{\textit{layer}} \\
1 & 62.64 & 70.72 & 72.26 & \textbf{80.22} & 71.76 & 71.24 & 64.56 (8.78) \\
2 & 63.02 & 70.72 & 72.26 & \textbf{80.22} & 71.76 & 71.24 & 64.96 (8.47) \\
5 & 65.44 & \textbf{86.18} & 68.88 & 79.22 & 73.30 & 73.10 & 65.42 (8.77) \\
10 & 67.18 & \textbf{87.78} & 80.56 & 79.88 & 71.62 & 74.28 & 65.46 (9.22) \\
20 & 68.10 & \textbf{87.80} & 81.82 & 82.84 & 72.10 & 74.66 & 80.36 (7.14) \\
50 & 68.84 & \textbf{90.08} & 88.14 & 88.14 & 66.84 & 80.12 & 88.09 (1.81) \\
5$^\dagger$ & 64.86 & \textbf{86.22} & -- & -- & -- & -- & -- \\
\bottomrule
\end{tabular}
\end{table}

\begin{table}[H]
\centering
\caption{ConvNeXt-B group restoration by budget (\%). Head groups pair an expansion row with its contraction column. Layer groups overshoot the budget by up to 4.7 points.}
\label{tab:convnext-groups}
\scriptsize
\setlength{\tabcolsep}{2.5pt}
\begin{tabular}{@{}rccccccc@{}}
\toprule
\% & Grad & Act & SqErr & Norm & Hess & Mag & Rand \\
\midrule
\multicolumn{8}{@{}l}{\textit{channel}} \\
1 & \textbf{92.36} & 84.90 & 87.40 & 87.72 & 89.12 & 85.48 & 87.71 (.52) \\
2 & \textbf{92.38} & 85.32 & 88.18 & 88.40 & 89.52 & 85.62 & 88.04 (.50) \\
5 & \textbf{92.82} & 85.64 & 88.84 & 88.62 & 90.12 & 85.68 & 88.40 (.24) \\
10 & \textbf{92.98} & 86.14 & 90.08 & 89.72 & 90.54 & 85.98 & 89.11 (.13) \\
20 & \textbf{93.56} & 87.04 & 91.08 & 90.10 & 91.28 & 86.56 & 89.75 (.34) \\
50 & \textbf{93.76} & 90.88 & 92.58 & 92.00 & 91.80 & 88.86 & 91.66 (.29) \\
\multicolumn{8}{@{}l}{\textit{head}} \\
1 & \textbf{91.08} & 85.96 & 85.44 & 85.70 & 89.72 & 85.32 & 88.03 (.78) \\
2 & \textbf{91.40} & 86.04 & 85.56 & 86.42 & 89.94 & 85.32 & 88.16 (.66) \\
5 & \textbf{91.70} & 86.72 & 86.94 & 86.50 & 90.32 & 85.22 & 88.78 (.55) \\
10 & \textbf{92.20} & 86.88 & 88.18 & 86.86 & 90.40 & 85.42 & 89.62 (.48) \\
20 & \textbf{92.70} & 88.10 & 89.76 & 88.98 & 91.10 & 87.18 & 90.55 (.38) \\
50 & \textbf{93.50} & 90.32 & 91.18 & 90.58 & 92.26 & 90.02 & 92.41 (.36) \\
\multicolumn{8}{@{}l}{\textit{block32}} \\
1 & \textbf{92.44} & 85.40 & 87.90 & 88.04 & 89.92 & 85.78 & 85.34 (.36) \\
2 & \textbf{92.48} & 85.40 & 88.30 & 88.30 & 90.66 & 85.90 & 85.67 (.30) \\
5 & \textbf{93.06} & 85.56 & 89.22 & 88.94 & 91.24 & 85.68 & 86.60 (.44) \\
10 & \textbf{93.16} & 86.64 & 89.60 & 90.04 & 91.92 & 85.96 & 87.86 (.48) \\
20 & \textbf{93.34} & 87.06 & 90.70 & 90.66 & 92.48 & 86.52 & 89.52 (.30) \\
50 & \textbf{93.84} & 91.08 & 92.38 & 91.94 & 92.82 & 89.04 & 92.56 (.31) \\
\multicolumn{8}{@{}l}{\textit{layer}} \\
1 & \textbf{91.06} & 84.92 & 85.22 & 85.64 & 90.30 & 85.06 & 88.16 (.46) \\
2 & \textbf{91.44} & 84.92 & 86.18 & 85.76 & 90.54 & 84.66 & 88.46 (.54) \\
5 & \textbf{92.12} & 84.92 & 86.42 & 86.08 & 90.54 & 85.08 & 88.98 (.50) \\
10 & \textbf{92.66} & 84.86 & 87.14 & 86.36 & 90.36 & 86.22 & 89.66 (.59) \\
20 & \textbf{93.52} & 85.64 & 87.58 & 87.02 & 91.42 & 86.24 & 90.52 (.52) \\
50 & \textbf{93.70} & 89.72 & 90.32 & 90.86 & 93.04 & 87.16 & 92.02 (.49) \\
\bottomrule
\end{tabular}
\end{table}

\begin{table}[H]
\centering
\caption{Actual restored fractions (\%) in historical uncapped layer simulations, across the displayed metrics and random seeds. Requested percentages are not matched actual budgets.}
\label{tab:layer-budgets}
\small
\setlength{\tabcolsep}{4pt}
\begin{tabular}{@{}lrr@{}}
\toprule
Model & Requested & Actual range \\
\midrule
vit & 1 & 1.379--3.448 \\
vit & 2 & 2.069--4.138 \\
vit & 5 & 5.517--6.897 \\
vit & 10 & 10.345--12.414 \\
vit & 20 & 20.000--22.069 \\
vit & 50 & 50.345--51.724 \\
convnext & 1 & 1.010--5.024 \\
convnext & 2 & 2.190--6.380 \\
convnext & 5 & 5.024--6.380 \\
convnext & 10 & 10.029--13.272 \\
convnext & 20 & 20.021--24.414 \\
convnext & 50 & 50.015--54.096 \\
\bottomrule
\end{tabular}
\end{table}

\section{Salient-region Calibration on ImageNet-100}

Table~\ref{tab:saliency-controls} compares the salient quarter of regions against two calibration controls: a random quarter of regions and all regions.

\begin{table}[H]
\centering
\caption{Activation weighting calibrated on salient (Sal.), random (Rnd.), or all (All) regions; top-1 (\%) at 1\% and 5\% restored.}
\label{tab:saliency-controls}
\scriptsize
\setlength{\tabcolsep}{2.5pt}
\begin{tabular}{@{}lcccccc@{}}
\toprule
& \multicolumn{3}{c}{1\%} & \multicolumn{3}{c}{5\%} \\ \cmidrule(lr){2-4}\cmidrule(l){5-7} & Sal. & Rnd. & All & Sal. & Rnd. & All \\
\midrule
ViT-B/16 weight & 89.26 & 89.30 & 89.18 & 91.00 & 90.72 & 90.80 \\
ViT-B/16 channel & 87.00 & 86.82 & 86.82 & 88.04 & 88.14 & 88.06 \\
ConvNeXt-B weight & 86.16 & 86.10 & 86.08 & 87.20 & 87.46 & 87.46 \\
ConvNeXt-B channel & 84.98 & 85.06 & 85.06 & 85.72 & 85.86 & 85.86 \\
\bottomrule
\end{tabular}
\end{table}

\section{Native Deployment}

\begin{table*}[t]
\centering
\caption{Native RTX 3080 measurements. Restored configurations use deployment-shaped STE calibration, seed 0. Resident storage and batch-32 eager peak are MiB; batch-1 latency is ms. Throughput is images/s. The speedup $S_{32}$ is relative to the BF16 control paired with each point, so standalone BF16 rows need not reproduce every ratio. Timing values are medians across three sessions; isolated memory is measured separately. Dashes mark points without a selected isolated peak measurement.}
\label{tab:3080}
\footnotesize
\setlength{\tabcolsep}{4pt}
\begin{tabular}{@{}llrrrrrr@{}}
\toprule
Model & Configuration & Top-1 (\%) & Resident & B1 & B32 & $S_{32}$ & Peak B32 \\
\midrule
ConvNeXt & Dense BF16 & 94.30 & 167.02 & 2.131 & 1008.3 & 1.000 & 463.96 \\
ConvNeXt & W4A8, unrestored & 89.76 & 85.39 & 2.385 & 998.3 & 0.997 & -- \\
ConvNeXt & W8A8, unrestored & 94.10 & 85.39 & 2.359 & 1001.0 & 0.992 & 491.97 \\
ConvNeXt & W4A8 + 2\% BF16 & 92.86 & 87.48 & 3.269 & 912.1 & 0.916 & 422.79 \\
ConvNeXt & W4A8 + 5\% BF16 & 93.10 & 90.18 & 3.103 & 888.0 & 0.894 & 415.12 \\
ViT & Dense BF16 & 93.48 & 163.47 & 2.652 & 665.2 & 1.000 & 346.66 \\
ViT & W4A8, unrestored & 74.12 & 82.76 & 2.224 & 796.9 & 1.192 & -- \\
ViT & W8A8, unrestored & 93.52 & 82.76 & 2.227 & 794.4 & 1.191 & 317.91 \\
ViT & W4A8 + 2\% BF16 & 89.10 & 84.66 & 2.520 & 754.5 & 1.130 & 321.39 \\
ViT & W4A8 + 5\% BF16 & 90.18 & 87.28 & 2.844 & 732.2 & 1.101 & 320.48 \\
\bottomrule
\end{tabular}
\end{table*}

These runs use all 5,000 ImageNet-100 validation images. On the RTX 5080 Laptop GPU, Table~\ref{tab:deploy-pairs} shows the twenty ViT channel/head comparisons behind Figure~\ref{fig:deployment-throughput}, and Table~\ref{tab:deploy-memory} lists their recorded memory measurements and the ConvNeXt results. Each timing comparison has its own BF16 control. We match archived timing and memory reports by their bundle checksum and backend. The original mask tensors are unavailable for a new tensor-level check.

On the RTX 3080, Table~\ref{tab:3080} compares the widened-code W4A8 path with full W8A8. Warmed timings use three interleaved sessions, with four forwards per CUDA-graph replay. Separate fresh processes measure the allocator peak. Resident storage includes live weight, scale, padding, index, and fallback tensors. Driver and external allocations are outside the allocator measurement.

The historical native Block128 loader discarded partially selected output rows. In a checked ViT bundle targeting 5\%, it retained only 791,040 of 4,276,224 selected weights. We exclude those native runs. The Block128 simulations use a distinct weight restoration path.

\begin{table}[H]
\centering
\caption{ViT-B/16 NVFP4 with restored channels (C) or heads (H): top-1 (\%), batch-1 latency (ms), and batch-32 throughput (img/s). Rnd./All reg.: activation weighting calibrated on random or all regions. The 20 rows compare matched metric and budget cases. Dense BF16 batch-1 latency ranged 2.00--2.47\,ms across the broader 21-run archive.}
\label{tab:deploy-pairs}
\scriptsize
\setlength{\tabcolsep}{2.2pt}
\begin{tabular}{@{}lrrrrrrr@{}}
\toprule
& & \multicolumn{2}{c}{Top-1} & \multicolumn{2}{c}{B1 (ms)} & \multicolumn{2}{c}{B32 (img/s)} \\ \cmidrule(lr){3-4}\cmidrule(lr){5-6}\cmidrule(l){7-8}Metric & \% & C & H & C & H & C & H \\
\midrule
Grad & 2 & 92.86 & 92.90 & 2.08 & 1.94 & 1,249 & 1,129 \\
Act & 2 & 91.92 & 91.82 & 1.62 & 1.77 & 1,335 & 1,211 \\
SqErr & 2 & 91.88 & 91.50 & 2.06 & 2.02 & 1,223 & 1,072 \\
Norm & 2 & 91.72 & 91.68 & 2.50 & 2.04 & 1,228 & 1,079 \\
Hess & 2 & 92.38 & 92.34 & 2.29 & 2.32 & 1,203 & 1,102 \\
Mag & 2 & 91.94 & 91.76 & 1.94 & 2.34 & 1,247 & 1,089 \\
Rand & 2 & 91.80 & 91.50 & 2.18 & 2.33 & 1,236 & 1,086 \\
Sal. & 2 & 91.98 & 91.80 & 2.00 & 1.74 & 1,231 & 1,225 \\
Rnd. reg. & 2 & 91.90 & 91.76 & 1.98 & 1.78 & 1,247 & 1,240 \\
All reg. & 2 & 91.78 & 92.04 & 2.29 & 1.78 & 1,238 & 1,249 \\
\midrule
Grad & 5 & 93.52 & 92.92 & 2.25 & 2.06 & 1,174 & 1,052 \\
Act & 5 & 92.08 & 91.84 & 2.11 & 1.91 & 1,200 & 1,052 \\
SqErr & 5 & 91.98 & 91.68 & 2.31 & 1.98 & 1,179 & 1,053 \\
Norm & 5 & 91.68 & 91.80 & 2.14 & 1.96 & 1,189 & 1,062 \\
Hess & 5 & 92.34 & 91.90 & 2.13 & 1.92 & 1,175 & 1,060 \\
Mag & 5 & 91.88 & 91.82 & 2.01 & 1.96 & 1,183 & 1,047 \\
Rand & 5 & 91.96 & 91.64 & 2.11 & 1.96 & 1,196 & 1,055 \\
Sal. & 5 & 92.18 & 91.98 & 2.04 & 2.04 & 1,183 & 1,058 \\
Rnd. reg. & 5 & 92.04 & 92.04 & 2.15 & 2.31 & 1,191 & 1,054 \\
All reg. & 5 & 92.14 & 92.00 & 2.08 & 2.01 & 1,187 & 1,056 \\
\bottomrule
\end{tabular}
\end{table}

\begin{table}[H]
\centering
\caption{Resident model tensors and peak allocated GPU memory under CUDA graphs (MiB). Sal./All reg.: activation weighting calibrated on salient or all regions.}
\label{tab:deploy-memory}
\scriptsize
\setlength{\tabcolsep}{3pt}
\begin{tabular}{@{}lrrr@{}}
\toprule
Configuration & Resident & Peak B1 & Peak B32 \\
\midrule
\multicolumn{4}{@{}l}{\textit{ViT-B/16}} \\
Dense BF16 & 163.4 & 238.5 & 392.4 \\
NVFP4, 0\% & 46.2 & 116.1 & 269.9 \\
2\% Act channel & 48.6 & 118.6 & 272.4 \\
2\% Grad channel & 49.0 & 118.9 & 273.0 \\
2\% Sal. channel & 48.9 & 120.0 & 274.1 \\
5\% Act channel & 52.5 & 123.7 & 278.1 \\
5\% All reg. channel & 52.6 & 122.6 & 277.2 \\
5\% Grad channel & 52.7 & 123.6 & 278.5 \\
5\% Sal. channel & 52.6 & 123.4 & 278.3 \\
5\% Act head & 52.6 & 124.1 & 325.3 \\
\multicolumn{4}{@{}l}{\textit{ConvNeXt-B}} \\
Dense BF16 & 167.0 & 239.7 & 509.8 \\
NVFP4, 0\% & 48.4 & 121.2 & 391.2 \\
2\% Act channel & 51.2 & 124.1 & 395.0 \\
2\% Grad channel & 50.9 & 124.0 & 397.2 \\
2\% Sal. channel & 51.2 & 124.7 & 397.5 \\
5\% Act channel & 54.8 & 127.7 & 400.4 \\
5\% Grad channel & 54.4 & 127.2 & 399.7 \\
5\% Sal. channel & 54.8 & 127.7 & 399.4 \\
\bottomrule
\end{tabular}
\end{table}

\FloatBarrier
\section{Baseline and Calibration Controls}
\label{app:controls}

The additional campaign evaluates 169 configurations on all 5,000 ImageNet-100 validation images. The quantizer comparison in Table~\ref{tab:numerical-controls} includes per-channel and per-16-value INT4, FP4 with FP32 scales, and NVFP4 numerical references. NVFP4 uses an E2M1 codebook, E4M3 scales for blocks of 16, and an additional FP32 tensor scale. Ignoring padding and tensor-scale overhead, FP32 block scales cost $4+32/16=6$ bits per weight, and FP8 block scales cost $4+8/16=4.5$. A label-free search that chooses scales by blockwise weight MSE lowers or preserves weight reconstruction error but gives slightly lower task accuracy for both backbones.

\begin{table}[H]
\centering
\caption{Additional unrestored controls, top-1 accuracy (\%). The native results use the RTX 3080. Other quantized rows are numerical references. Fallback coverage and rounding conventions differ between the stated paths.}
\label{tab:numerical-controls}
\footnotesize
\setlength{\tabcolsep}{3pt}
\begin{tabular}{@{}lrr@{}}
\toprule
Configuration & ViT & ConvNeXt \\
\midrule
Dense FP32 & 93.50 & 94.24 \\
Dense BF16 & 93.48 & 94.30 \\
INT4/channel, FP32 & 70.34 & 85.26 \\
INT4/channel, BF16 & 70.60 & 85.36 \\
INT4/block16 FP32 scales & 91.32 & 93.56 \\
FP4/block16 FP32 scales & 93.20 & 94.04 \\
INT4/block16 FP8 scales & 91.02 & 93.38 \\
NVFP4 weights, FP32 & 92.84 & 93.88 \\
NVFP4 W-only, BF16 & 92.74 & 93.94 \\
NVFP4 W-only, matched rounding & 92.82 & 93.82 \\
NVFP4 W+A reference & 91.62 & 93.38 \\
NVFP4 W+A, MSE scales & 91.50 & 93.08 \\
W4A16 deployment-shaped ref. & 70.32 & 90.06 \\
Native W4A8, unrestored & 74.12 & 89.76 \\
Native W8A8, unrestored & 93.52 & 94.10 \\
\bottomrule
\end{tabular}
\end{table}

\subsection{Gradient evaluation point}

Original-point calibration evaluates per-image gradients at the FP32 weights. Quantized-point calibration substitutes the same per-channel fake-INT4 weights while retaining FP32 activations and execution. Both weight points use the same INT4 residuals in the score and the same images within each calibration seed. Deployment-shaped calibration also uses a W4A8 reference forward pass, BF16 arithmetic, and native fallback coverage, with straight-through quantizers in the backward pass. We evaluate all resulting masks with the native RTX 3080 backend.

\begin{table}[t]
\centering
\caption{Native RTX 3080 top-1 (\%, mean and sample SD over three matched calibration subsets). Original and quantized gradients use the original and fake-INT4 weights, respectively, with FP32 execution. STE uses the deployment-shaped reference.}
\label{tab:calibration}
\footnotesize
\setlength{\tabcolsep}{2.2pt}
\begin{tabular}{@{}lcccc@{}}
\toprule
& \multicolumn{2}{c}{ViT-B/16} & \multicolumn{2}{c}{ConvNeXt-B} \\
\cmidrule(lr){2-3}\cmidrule(lr){4-5}
Score & 2\% & 5\% & 2\% & 5\% \\
\midrule
Activation & $63.89{\pm}0.27$ & $88.04{\pm}0.05$ & $90.01{\pm}0.06$ & $89.87{\pm}0.06$ \\
Original & $76.06{\pm}1.79$ & $81.93{\pm}1.31$ & $92.72{\pm}0.02$ & $93.01{\pm}0.23$ \\
Quantized & $89.16{\pm}0.04$ & $90.31{\pm}0.19$ & $92.56{\pm}0.12$ & $93.05{\pm}0.02$ \\
STE & $88.89{\pm}0.29$ & $90.21{\pm}0.05$ & $92.85{\pm}0.07$ & $93.02{\pm}0.08$ \\
\bottomrule
\end{tabular}
\end{table}

At 2\% restoration on ViT, moving from original-point to quantized-point gradients gives paired gains of 15.14, 12.42, and 11.74\pp{} across the three calibration subsets (Table~\ref{tab:calibration}). The paired 95\% intervals are [14.06, 16.22], [11.36, 13.46], and [10.74, 12.76]. On ConvNeXt, the corresponding intervals include zero at 2\% and 5\% restoration.

\subsection{Layer allocation and activation precision}

To distinguish layer allocation from channel choice, we draw three random masks with the same per-layer row counts as each scored mask. At 5\% restoration, the original ViT gradient mask reaches 82.36\% in the native RTX 3080 path, versus 71.38--74.80\% for its matched random masks. The ConvNeXt gradient mask reaches 92.88\%, versus 91.10--91.60\%. ViT activation selection also exceeds its matched controls, while ConvNeXt activation selection falls below them. These controls use the original calibration statistics, separately from the three-subset gradient comparison.

The fixed-code NVFP4 reference holds the complete low-precision weight codes and scales fixed and varies whether the selected rows use BF16 weights, BF16 inputs, or both. For the 5\% ViT gradient mask, these arms reach 92.16\%, 92.62\%, and 93.12\%, compared with 91.62\% when both remain quantized. For the 2\% ConvNeXt gradient mask, the corresponding figures are 93.14\%, 93.92\%, and 93.84\%, compared with 93.38\%. Activation precision thus contributes to recovery for these masks. Ordinary restoration also changes packing and execution, so the numerical control isolates the two precision choices only within the fixed-code reference.

\subsection{Uncertainty}

We use 10,000 paired bootstrap draws, conditional on each fixed mask. We resample image outcomes within classes for paths with independent per-image execution. NVFP4 tensor-wide activation scales couple images within batches, so we resample whole evaluation batches for comparisons involving those paths. The intervals describe the saved partition with batches of 32 and a smaller final batch. The 119 comparisons are exploratory and reported pointwise.

\end{document}